\documentclass[10pt]{article}
\usepackage[preprint]{tmlr}
\usepackage{amsmath,amssymb,amsthm}
\usepackage{booktabs}
\usepackage{graphicx}
\usepackage{microtype}
\usepackage{xcolor}
\usepackage{hyperref}
\usepackage{url}

\hypersetup{
  pdfauthor={Patrick Cooper and Alvaro Velasquez},
  pdftitle={When Does the Prediction Goal Change the Next Intervention?},
  colorlinks=true,
  linkcolor=blue!55!black,
  citecolor=blue!55!black,
  urlcolor=blue!55!black
}

\newtheorem{proposition}{Proposition}

\newtheorem{corollary}{Corollary}

\newcommand{\E}{\mathbb{E}}

\title{When Does the Prediction Goal Change\\the Next Intervention?}

\author{\name Patrick Cooper \quad and \quad Alvaro Velasquez\\
\addr University of Colorado Boulder}

\begin{document}
\raggedbottom

\maketitle

\begin{abstract}
When does an experimenter need to clarify which outputs matter? For Gaussian responses on a known causal graph, we give a finite test for whether one intervention maximizes predictive information across a range of priorities and scales. A setting can win at both ends of a scale interval and lose in between. For one output, we prove a sharp bound on how often two settings can exchange rank. At equal priorities, our test confirmed stability on 52 of 64 simulated menus, compared with 33 for a simple margin test. Changing priorities alone could reverse 45 choices. Across 192 systems, the planner met our improvement criterion in seven of 16 comparisons with other objectives. On 32 other systems, a frozen language model read 56 of 64 synthetic work orders correctly. Relative to equal priorities, geometric mean normalized prediction error on the 24 requested outputs fell by 48\% with the model and by 59\% with the goal supplied directly. Both approaches increased error averaged over all 48 outputs. The model's advantage over a tailored phrase rule was uncertain (error ratio $0.702$, 95\% interval $0.490$ to $1.005$).
\end{abstract}

\section{Introduction}
\label{sec:intro}
A calibration engineer has one measurement left. Two groups of outputs share the same rig. The work order says \emph{We signed off on B last night. A still blocks release.} Should the engineer spend the last measurement on a relay that affects A alone or on one upstream of both groups?\footnote{AI tools assisted with manuscript drafting and editing, synthetic work orders, programming, numerical analysis and review.}

If the same setting is best for both groups, even a perfect reading of the order cannot improve the next decision. If the best settings differ, confusing the two groups can send the experiment in the wrong direction.

In Active Causal Experimentalism (ACE), a structural causal model describes how a setting affects downstream measurements. A numerical planner scores settings by the information they provide about future responses. The operator can name the output group directly or let a language model extract it from a work order.

\begin{figure}[htbp]
\centering
\includegraphics[width=.98\linewidth]{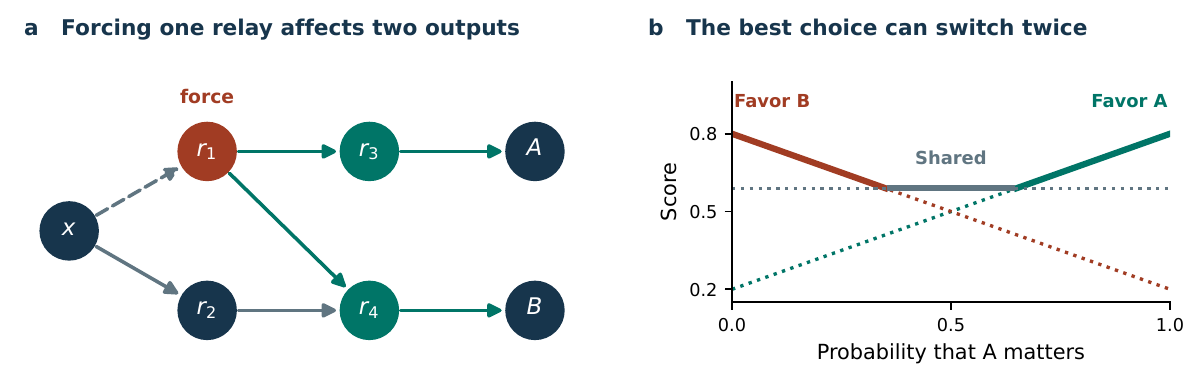}
\caption{Two parts of the decision. Left, forcing relay $r_1$ cuts the dashed link and changes both downstream branches. For clarity we omit the context inputs to the downstream relays and measured outputs. Right, each line gives an illustrative intervention's expected score. The upper envelope picks the action. A message can change the optimal choice when it moves the probability across a crossing.}
\label{fig:design}
\end{figure}

We test whether the same setting wins across plausible goals and scales by comparing rivals one output at a time. We then trace how a misread order changes the measurements and the final prediction error.

\section{Choosing an intervention for a prediction goal}
\label{sec:selection}

\paragraph{What the experimenter can change.}
The rig has a common input $x$, adjustable relays $r_i$ and measured outputs $y_i$. At the natural setting each relay follows $r_i^0=a_i x+b_i$. With natural data alone we cannot learn how a response changes when we vary $r_i$ independently of $x$. For instance, the functions $x+r_i$ and $(1+a_i)x+b_i$ agree on every natural observation. Forcing the relay to a different level separates them. The design question is which relay to force and by how much.

The structural causal model (SCM) specifies how the other relays respond to a change. Write $D$ for the weighted adjacency matrix in parent-before-child order, with $D_{ij}$ the direct effect of relay $j$ on relay $i$. The relay equations are $r=r^0+D(r-r^0)$. An intervention $a=(j,d)$ replaces the equation for $j$ by $r_j=d$. Then
\begin{equation}
 r(a)=r^0+H_{\cdot j}(d-r_j^0),\qquad H=(I-D)^{-1}.
 \label{eq:propagation}
\end{equation}
Indeed $H=I+D+\cdots+D^{m-1}$ for $m$ relays in an acyclic graph. Its $j$th column sums products of edge weights over all paths from $j$, including the empty path. Ancestors stay at their natural values. Two paths can reinforce or cancel. Counting descendants alone misses this distinction.

Before each intervention we observe the natural context and a menu of legal settings. One paid call measures \emph{every} output once. Conditional on the previous observations, each response has an independent Gaussian linear model
\begin{equation}
 Y_i(a)=z_i(a)^\top\theta_i+\epsilon_i,\qquad
 z_i(a)=\phi(x,r_i(a)),\qquad
 \theta_i\sim\mathcal N(\mu_i,C_i),\quad
 \epsilon_i\sim\mathcal N(0,\sigma_i^2).
\end{equation}
We condition throughout on the observed history, context and menu. The context and menu reveal no additional information about the coefficients given the history. Each posterior covariance $C_i$ is positive definite. The fresh errors are mutually independent and independent of the parameters. We assume known propagation and positive noise variances. The unknowns are the response functions. In our experiments
$\phi(x,r)=(1,x,x^2,r,xr,r^2)^\top$.

\paragraph{Which predictions matter?}
Let $u_i$ be the features at a future setting drawn from the working reference distribution. We pair every startup context with every startup level of relay $i$ so the prediction goal includes settings outside the natural line when the relay varies. The reference needs no further readings. Define
\begin{equation}
 G_i=\E[u_i u_i^\top],\qquad V_i=\operatorname{Cov}(u_i),\qquad
 s_i^2=\operatorname{tr}(V_i C_i)+\mu_i^\top V_i\mu_i .
 \label{eq:scale}
\end{equation}
In our systems each coordinate has at least three distinct startup levels almost surely. Thus $G_i$ has full rank because a quadratic that vanishes on the entire product grid vanishes identically. For fixed coefficients the variance of the structural response over this reference is $\theta_i^\top V_i\theta_i$. Its posterior mean is $s_i^2$. A change of output units multiplies both the signal and the noise. We therefore scale the query by the signal standard deviation. We assume $s_i^2>0$ for all active outputs. Dividing by a posterior mean variance is a proxy for relative importance. In general it differs from taking a posterior expectation of a normalized error.

Choose $B_i$ satisfying $B_i^\top B_i=G_i$. To specify how precisely we care to resolve predictions, choose $\lambda>0$ and define a hypothetical noisy target
\begin{equation}
 T_i=\sqrt{\lambda}\,B_i\theta_i/s_i+\eta_i,\qquad \eta_i\sim\mathcal N(0,I).
 \label{eq:target}
\end{equation}
The independent noise $\eta_i$ sets a resolution for design. No device returns $T_i$. Stacking all reference rows weighted by the square roots of their probabilities gives one $B_i$. A square root of $G_i$ gives the same score using only six coordinates.

\paragraph{The rule.}
At each decision fix the reference, scale and output priorities $w_i\geq0$ with $\sum_i w_i=1$. The priorities may come directly from a work order. ACE chooses the legal setting with the highest weighted information about the targets. Gaussian conditioning gives
\begin{align}
 C_i^{\mathrm{cond}}&=(C_i^{-1}+\lambda G_i/s_i^2)^{-1}, \label{eq:reduced}\\
 J_i(z)&=I(Y_i;T_i\mid z,\text{history})
 =\tfrac12\log\frac{\sigma_i^2+z^\top C_i z}{\sigma_i^2+z^\top C_i^{\mathrm{cond}} z}.
 \label{eq:score}
\end{align}
Here $C_i^{\mathrm{cond}}$ is the covariance of $\theta_i$ conditional on $T_i$. The denominator is the resulting variance of the next reading. Subtracting Gaussian conditional entropy from marginal entropy proves~\eqref{eq:score}. We implement the choice as
\begin{equation}
 a^\star \in \arg\max_{a=(j,d)}
 \sum_{i:H_{ij}\ne 0}w_i\{J_i(z_i(a))-J_i(z_i^0)\},
 \qquad z_i^0=\phi(x,r_i^0).
 \label{eq:decision}
\end{equation}
We subtract the same natural score from each candidate. Only outputs that move need evaluation. The difference can be negative if forcing a relay sacrifices a useful natural measurement. After one actual call we update each posterior and recompute the scales. Equation~\eqref{eq:decision} is a one-step objective. It provides no general guarantee on the number of calls needed to reach a particular error.

For full-rank $G$, there is an equivalent way to see the connection to goal-oriented Bayesian design \citep{attia2018goal}. Drop the output index and let $C^+$ be the covariance after the proposed measurement. Holding the scale fixed, set $R=s^2G^{-1}/\lambda$. Then
\begin{equation}
 2J(z)=\log\det(C+R)-\log\det(C^++R).
 \label{eq:logdet}
\end{equation}
Indeed, using a square invertible $B$ in~\eqref{eq:target}, multiplying $T$ by $s B^{-1}/\sqrt{\lambda}$ gives the coefficients plus independent noise of covariance $R$. The entropy difference yields the identity. The design choice is the shape and normalization of this noise, which determine the prediction directions we resolve.

\subsection{When does the choice differ from classical designs?}
\label{sec:resolution}

\begin{proposition}[Resolution and output units]\label{prop:spectrum}
Suppress the output index. Let $M=C^{1/2}G C^{1/2}/s^2$ have orthonormal eigenvectors $v_k$ with eigenvalues $d_k$. Put $q=C^{1/2}z$ and $b=\sigma^2+\|q\|^2$. Then
\begin{equation}
 1-\exp(-2J(z))=
 \frac{1}{b}\sum_k (v_k^\top q)^2\,\frac{\lambda d_k}{1+\lambda d_k}.
 \label{eq:spectral}
\end{equation}
The rule is invariant to separate nonzero rescalings of each output with its model and noise. As $\lambda$ tends to zero, $2J(z)/\lambda$ tends to integrated variance reduction divided by $s^2$. As $\lambda$ tends to infinity and $G$ has full rank, $2J(z)$ tends to the increase in log precision determinant.
\end{proposition}
\begin{proof}
Factor $C^{\mathrm{cond}}=C^{1/2}(I+\lambda M)^{-1}C^{1/2}$ in~\eqref{eq:score} and diagonalize $M$. Scaling an output by $c$ multiplies $\mu$ by $c$ and $C,\sigma^2,s^2,C^{\mathrm{cond}}$ by $c^2$, leaving the ratio unchanged. Differentiating at zero gives $z^\top CGCz/(b s^2)$, since the covariance reduction after measuring $z$ is $Czz^\top C/b$. With full rank, each spectral factor tends to one. The resulting $\log(b/\sigma^2)$ is the determinant increase by the matrix determinant lemma.
\end{proof}

For example, take centered features in two dimensions, $C=I$, $\mu=0$, $\sigma^2=1$ and $G=\operatorname{diag}(9,1)$. Then $s^2=10$. At $\lambda=10$ the three criteria select three different measurements.
\begin{center}
\begin{tabular}{@{}lccc@{}}
\toprule
Features $z$ & Variance reduction & $1-\exp(-2J)$ & Log determinant gain \\
\midrule
$(1,0)$ & $\textbf{4.500}$ & $0.450$ & $\log 2$\\
$(1,1)$ & $3.333$ & $\textbf{0.467}$ & $\log 3$\\
$(0,2)$ & $0.800$ & $0.400$ & $\log \textbf{5}$\\
\bottomrule
\end{tabular}
\end{center}
Variance reduction favors the first direction because of its large reference weight. Parameter information favors the strongest measurement regardless of direction. The spectral factors $0.9$ and $0.5$ give a measurement sensitive to both directions the largest finite-resolution score.

The scores vary smoothly with resolution, but the chosen setting can change abruptly. Write $t=\lambda/s^2$, $u=9t/(1+9t)$ and $v=t/(1+t)$. The three fractions are $u/2$, $(u+v)/3$ and $4v/5$. The middle measurement wins strictly when $7/9<t<19/9$. Thus at $\lambda=10$ it stays best for every assumed squared scale between $90/19$ and $90/7$, excluding the endpoints.

\begin{proposition}[A check on the winning intervention]\label{prop:margin}
Let $F(a)=\sum_i w_iJ_i(z_i(a))$ at the current history. Suppose an alternative set of positive squared scales satisfies $|\log(\tilde s_i^2/s_i^2)|\leq e_i$. The winner $a^\star$ is unchanged if every competing $a$ satisfies
\begin{equation}
 F(a^\star)-F(a)>
 \tfrac12\sum_{i:z_i(a^\star)\ne z_i(a)} w_i e_i .
 \label{eq:margin}
\end{equation}
\end{proposition}
\begin{proof}
Let $u=\log s^2$ and $K=C^{\mathrm{cond}}$. Then $\partial K/\partial u=K-KC^{-1}K$, which lies between zero and $K$ in positive semidefinite order. Thus $\partial J/\partial u$ lies in $[-1/2,0]$ for every setting. Two settings share the same scale. The derivatives of their difference are bounded in magnitude by $1/2$ and cancel exactly on identical feature vectors. Integrate this bound along the segment in log scales and sum the weighted changes.
\end{proof}

This gives an observable sensitivity check for a proposed change of scales. An output unaffected by either intervention cannot overturn the choice, however uncertain its scale. The check holds for a fixed posterior and menu. It supplies neither bounds on the unknown true signal variance nor a guarantee after the next observation.

\subsection{An exact test under uncertain priorities and scales}
The margin in Proposition~\ref{prop:margin} is easy to check but conservative. We can also decide exactly whether one intervention is optimal under all allowed priorities and scales.

Fix the history and the legal menu. Let the possible nonnegative output weights form a nonempty polytope $\mathcal W$ in the probability simplex. For two groups A and B, spread each group weight uniformly over its outputs. If the note admits any probability of prioritizing A between $0.4$ and $0.6$, take the line segment between the two corresponding weight vectors. Allow the effective precisions $t_i=\lambda/s_i^2$ to vary independently in positive closed bounded intervals $I_i$, independently of the weights. This product assumption matters. The result is a worst-case statement over the declared set of possibilities.

\begin{proposition}[A common maximizer for all priorities and scales]\label{prop:robust}
For a proposed setting $a$ and a rival $b$, use $J_i(a;t)$ as shorthand for~\eqref{eq:score} at $z_i(a)$ with effective precision $t$. Define
\[
 m_i(a,b)=\min_{t\in I_i}\{J_i(a;t)-J_i(b;t)\}.
\]
A setting $a$ is optimal throughout the allowed set if and only if
\begin{equation}
 M(a,b):=\min_{w\in\operatorname{vert}(\mathcal W)}
 \sum_{i:z_i(a)\ne z_i(b)} w_i\,m_i(a,b)\ \geq\ 0
 \qquad\text{for every rival }b.
 \label{eq:robust}
\end{equation}
For a nonconstant difference, it suffices to evaluate the endpoints and the real roots in the interval of a polynomial of degree at most $2r_i-2$. Here $r_i$ counts the distinct positive eigenvalues of $C_i^{1/2}G_i C_i^{1/2}$. A constant difference requires only one evaluation.
\end{proposition}

The two settings must share the same precision at a given output. Minimizing one score and maximizing the other separately could therefore exaggerate the loss. We minimize their difference instead. Its derivative is rational. The worst precisions can differ across outputs, so we combine the individual minima and check the vertices of the weight polytope.

For six features the degree is at most ten. Appendix~\ref{app:robust} proves the result. A positive minimum over all distinct rivals gives a unique winner. A zero minimum permits a tie. A negative minimum supplies a rival that strictly beats the proposed setting somewhere in the allowed set. If only one common $\lambda$ varies, the precisions move together. In that case stability over an enclosing box remains sufficient, but a reversal inside the box may be infeasible.

\paragraph{How costly could a wrong choice be?}
Writing $F_{w,t}$ for the weighted score at priorities $w$ and precisions $t$, the worst one-step regret of choosing $a$ is
\begin{equation}
 \max_{w,t}\left\{\max_b F_{w,t}(b)-F_{w,t}(a)\right\}
 =\max_b\{-M(a,b)\}.
 \label{eq:worst_regret}
\end{equation}
The maximization over $b$ includes $a$ itself with $M(a,a)=0$. The identity follows by exchanging the two maxima. This measures the largest score one could forgo in nats under the specified uncertainty. A stable intervention has zero regret. A reversal can have arbitrarily small cost.

\begin{corollary}[Sharp bound on ties for one output]\label{cor:ties}
For one output, fix the posterior, reference, noise variance and two settings. Let $r\geq 1$ count the distinct positive eigenvalues of $C^{1/2}GC^{1/2}$. Unless their scores agree identically, the two settings tie at most $r-1$ times as the effective precision $t$ varies over $(0,\infty)$. For any such spectrum, one can realize crossings at any $r-1$ prescribed distinct positive precisions by choosing the feature vectors freely.
\end{corollary}

Thus for one output with $r\leq 2$, a setting optimal at both endpoints is optimal throughout the interval. Losing in the interior would require two distinct ties with the same rival. This conclusion concerns the sign of a single score difference. It does not locate its minimum or extend to weighted sums of scores. Appendix~\ref{app:robust} gives the proof.

\paragraph{Why three distinct eigenvalues suffice.}
For one output take $C=I$, $\sigma^2=1$ and $G=\operatorname{diag}(1,4,16)$. Consider two settings whose componentwise squared features are $(32/23,0,17/23)$ and $(0,5/4,0)$. Write $q_a(t)=1-\exp(-2J(a;t))$. From Eq.~\eqref{eq:spectral},
\begin{align*}
 q_a(t)-q_b(t)
 &=\frac{4}{9}\frac{t}{1+t}
 -\frac{5}{9}\frac{4t}{1+4t}
 +\frac{17}{72}\frac{16t}{1+16t} \\
 &=\frac{8t(t-1/4)(t-1)}{(1+t)(1+4t)(1+16t)}.
\end{align*}
The first setting wins at both ends of $[1/8,2]$ but loses at $1/2$. This example uses freely chosen features, separate from the quadratic relay simulations.
\section{When can a clearer goal change the next intervention?}
\label{sec:value}

Return to the work order in Section~\ref{sec:intro}. If A is the priority, we assign equal weights to the outputs in A and zero weight to B. We reverse these weights if B is the priority. We first consider an ideal decision maker who knows the probability of each interpretation. The language experiment later tests a reader that must commit to a single group.

\paragraph{When would better reading change the experiment?}
For a fixed history let $F_A(a)$ and $F_B(a)$ denote the two group averages of~\eqref{eq:score}. If $p$ is the posterior probability that the intended group is $A$, the best expected one-step score is
\begin{equation}
 L(p)=\max_a\{pF_A(a)+(1-p)F_B(a)\}.
 \label{eq:envelope}
\end{equation}
A reader that can express uncertainty could supply $p$. We test hard choices $p\in\{0,1\}$, with $p=1/2$ for the equal-weight control. The two groups partition the outputs into sets of 24, so equal group weights give uniform output weights. Figure~\ref{fig:design} illustrates the distinction.

\begin{proposition}[Value of learning the priority]\label{prop:priority}
Suppose a message changes only the probabilities of the two priorities. Let $P$ be the conditional probability of $A$ after receiving it, with $\E[P]=p_0$. With a finite menu the value of the message for one-step design satisfies
\begin{equation}
 0\leq \E[L(P)]-L(p_0)
 \leq p_0L(1)+(1-p_0)L(0)-L(p_0).
 \label{eq:languagebound}
\end{equation}
The value is zero exactly when some fixed intervention maximizes the score almost surely across messages. This is the condition for zero information value in the decision problem studied by \citet{delara2019payoffs}.
\end{proposition}
\begin{proof}
The maximum of affine functions is convex, so Jensen's inequality gives the lower bound and the chord between the endpoints gives the upper bound. Fix a maximizing action at $p_0$. Its expected score after the message is still $L(p_0)$. Its pointwise shortfall is nonnegative, hence its expected shortfall is zero exactly when it is optimal almost surely. Conversely, any common maximizer attains both values.
\end{proof}

The best no-message value is $L(p_0)$, attained by equal group weights when $p_0=1/2$. Write $f_p(a)=pF_A(a)+(1-p)F_B(a)$. If the actual reader induces action $a_R$ based only on the message and fixed history, its expected improvement is
\[
 \underbrace{\E[L(P)]-L(p_0)}_{\text{value of the message}}
 -\underbrace{\E[L(P)-f_P(a_R)]}_{\text{loss from the decision}} .
\]
An informative message can therefore hurt when a hard choice discards uncertainty.

For equally likely groups, the upper bound has a direct interpretation. Let $a_0$ maximize the score at $p_0=1/2$. The value of learning the true group before acting is
\begin{equation}
 V_{\rm goal}=\frac{L(1)+L(0)}{2}-L(1/2)
 =\frac12\sum_{g\in\{A,B\}}\max_b\big[F_g(b)-F_g(a_0)\big].
 \label{eq:perfect}
\end{equation}
Each term includes $b=a_0$ and is nonnegative. The value is positive precisely when some setting strictly beats $a_0$ for at least one group. This measures the most a perfect message could add to the next score at fixed scales.

\subsection{From a choice to an experimental outcome}
A higher score need not imply lower realized prediction error. We therefore measure the effect of reading on complete experimental trajectories separately.

\paragraph{The cost of a misread order.}
Hold the system, random inputs, menus and noise draws fixed. Use the same tie rule and planner randomness. Posterior updates use only the realized data. Evaluation uses the intended target regardless of the declaration. Assume all terminal errors are positive. Run the same planner three times, once for each declared priority and once with equal weights. Write $\ell_g(h)$ for log terminal prediction error on the \emph{intended} group $g$ after following the trajectory for declaration $h$. Let $\bar g$ be the opposite group and $R$ a binary reader. Then
\begin{align}
 \ell_g(R)-\ell_g(g)
   &=\textbf{1}\{R\ne g\}\,\Delta_g,\qquad
     \Delta_g=\ell_g(\bar g)-\ell_g(g),\label{eq:regret}\\
 \ell_g(\mathrm{equal})-\ell_g(R)
   &=\big[\ell_g(\mathrm{equal})-\ell_g(g)\big]
      -\textbf{1}\{R\ne g\}\,\Delta_g .\label{eq:decompose}
\end{align}
The identity follows by considering the two declarations. The first term in brackets is the value of providing the goal directly. The second is the cost of translation. Even a perfect reader can only reproduce the direct field in this interface. The penalty $\Delta_g$ may be negative on a particular realization. Predicting the correct label most often and achieving the lowest error can therefore give different rankings.

\paragraph{Why a different measurement is necessary.}
Given common starting data and noise draws, if the two declared goals induce the same actions along the realized history, they produce the same readings and posteriors by induction. Their terminal errors then agree. A difference in translation accuracy alone cannot establish experimental utility. We measure how often the declared group changes, how often the intervention paths differ, and how the error changes on the intended outputs.
\section{Testing the intervention rule}
\label{sec:graphs}

\paragraph{Four structures.}
Each of 192 independently generated systems has one common context, 48 relays and 48 measured outputs. We draw 48 systems for each structure. In the parallel bank a change affects only the output paired with the selected relay. In six chains of length eight a change propagates down one chain. In a binary tree a relay can move several branches. The tree draws vary edge weights and labels on a single branching pattern. In six layers of eight, each relay after the first layer takes two random parents from the preceding layer. We permute the relay labels. The families vary propagation while keeping the number of outputs fixed.

\paragraph{One budget, one learner.}
We start with 32 paid natural observations. For each of the next 192 calls, every method receives the same context and 32 candidate pairs of a relay and a level from its startup readings. A policy selects one pair, observes all 48 responses and updates its own model. Across methods we share the system, initial observations, menus and additive noise draws. All use the correct response basis and noise variance. We compare acquisition rules under favorable modeling assumptions.

\paragraph{What counts as learning the response?}
For each output we integrate squared error in its predicted mean under independent draws of the context and natural relay level. We divide by the variance of its true mean under that law, then average the 48 ratios. This normalized mean squared error (NMSE) scores the individual functions under reassignment. It does not evaluate a terminal prediction obtained by composing estimated mechanisms. The policy has access only to its startup reference and data collected so far.

We evaluate after startup and every two calls thereafter. The primary cost is the first checkpoint with NMSE at most $0.04$ at that and every later checkpoint. A miss costs 224 calls, the same as a final-checkpoint success. We therefore also count successes. Every run consumes its full budget. These retrospective savings measure learning speed and would require an independent stopping rule to realize in a lab.

\paragraph{Prespecified comparison.}
We fixed absolute prediction information at $\lambda=300$ using prior development results. In Eq.~\eqref{eq:spectral} a direction receives half weight at $d_k=1/300$, corresponding to an uncertainty of about $5.8\%$ of the signal standard deviation in reference units. An operator who wants half weight at fractional standard deviation $\delta$ can set $\lambda=\delta^{-2}$ before collecting data. We have no evidence that 300 is optimal on a new instrument. Controls include D-optimal design, integrated variance reduction (IVR), signal-scaled IVR and an approximation to expected predictive information gain (EPIG). EPIG uses 64 reference pairs per output, whereas the other reference matrices use all 1,024. This approximation may disadvantage EPIG. Two more comparisons replace the estimated scale by one or assign 80\% of the query matrix to response contrasts. We control multiplicity over all 24 comparisons. We require at least 5\% lower mean cost, a positive lower 95\% confidence limit on savings, a Holm-adjusted two-sided $p<0.05$ and no fewer hits. The 5\% requirement applies to the observed difference. We require every family to pass against each of the four external objectives for a general claim within this experiment. Appendix~\ref{app:graph} gives the exact adaptations and all comparisons.
\subsection{When could the operator change the choice?}
\label{sec:menucheck}

We examined the first decision on 64 separate systems, 16 per family. After 32 natural readings we took the winner under equal priorities. We split the outputs at random into two groups of 24. We then varied the weight on A and allowed each squared scale to range from $s_i^2/1.10$ to $1.10s_i^2$. The factor of 1.10 illustrates sensitivity. In practice the experimenter should choose a range that reflects plausible errors in the scale used for each output. We planned this diagnostic after the planner, reader and propagation studies and fixed its protocol before generating the menus. Appendix~\ref{app:robust} describes the numerical checks.

\begin{table}[htbp]
\centering
\caption{Robustness of the first intervention. The first four counts are stable choices out of 16 under the interval calculation. The last four are counts out of 64. Margin uses only Proposition~\ref{prop:margin} at the priority endpoints. Stable and reversal allow both sources of uncertainty. The last column counts reversals already possible with fixed nominal scales.}
\label{tab:robust}
\small
\setlength{\tabcolsep}{4pt}
\begin{tabular}{@{}lrrrrrrrr@{}}
\toprule
Weight on A & Parallel & Chains & Tree & Layers & Margin & Stable & Reversal & Priority only\\
\midrule
$0.5$ & 7 & 14 & 16 & 15 & 33 & 52 & 12 & 0 \\
$[0.4,0.6]$ & 0 & 7 & 15 & 13 & 22 & 35 & 29 & 27 \\
$[0,1]$ & 0 & 2 & 14 & 3 & 13 & 19 & 45 & 45 \\
\bottomrule
\end{tabular}
\end{table}

At equal weights the grid and slope bounds confirmed 52 choices, including 19 the margin test left open (Table~\ref{tab:robust}). Endpoint scales sufficed to show all 12 reversals. None required an interior search, though the example in Section~\ref{sec:selection} shows why endpoints can miss a reversal. In a post hoc check, averaging the bounds on worst-case regret in~\eqref{eq:worst_regret} over the 64 menus gave $0.000209$ to $0.000225$ nats at equal weights.

With A's weight between $0.4$ and $0.6$, priorities alone reversed 27 choices. Allowing scale uncertainty exposed two more. These checks separate ambiguity about the operator's goal from sensitivity to the planner's own normalization.

Across the full range of priorities, 19 of 64 winners remained strictly best, including 14 of 16 trees and none of the parallel banks. A shared relay in a tree can inform both groups. A relay in a bank affects just one output. On the remaining 45 menus a change of priority alone could favor a different intervention.

\paragraph{How much was clarification worth?}
In a post hoc calculation we held the fitted scales fixed and treated A and B as equally likely. Learning the true group increased the best attainable score on those 45 menus. Equation~\eqref{eq:perfect} gave a mean gain of $0.027$ nats over all 64 menus, ranging from zero to $0.110$. The mean was $0.042$ in banks, $0.044$ in chains, $0.007$ in trees and $0.014$ in layers. These gains concern the next measurement. We assess final prediction error separately in Section~\ref{sec:text}.
\subsection{How quickly did the planners learn the responses?}
\begin{table}[tbp]
\centering
\caption{Mean calls to sustained NMSE at most $0.04$, including startup and charging misses at 224. Lower is better. Each column uses the same 48 systems for every row. The two controls below EPIG use no posterior scores.}
\label{tab:graph}
\begin{tabular}{@{}lrrrr@{}}
\toprule
Rule & Parallel & Chains & Tree & Layers\\
\midrule
ACE & 160.75 & 81.83 & 63.12 & 98.67 \\
Mixed & 161.50 & 81.67 & 63.08 & 98.62 \\
Unit scale & 168.96 & 82.75 & 63.67 & 103.21 \\
D-optimal & 168.08 & 85.83 & 64.29 & 105.00 \\
IVR & 182.71 & 86.67 & 64.75 & 107.08 \\
Scaled IVR & 173.46 & 83.67 & 61.83 & 98.83 \\
EPIG & 181.92 & 85.96 & 64.42 & 106.79 \\
Random & 224.00 & 215.88 & 190.71 & 222.79 \\
Least used & 221.83 & 139.79 & 100.75 & 155.04 \\
\bottomrule
\end{tabular}
\end{table}

\paragraph{Which differences survived a change in graph?}
ACE reached the error target on all 192 systems. It used fewer mean calls than D-optimal design in every family, with savings of $4.36\%$, $4.66\%$, $1.81\%$ and $6.03\%$ in Table~\ref{tab:graph} order. Only the layered comparison cleared the full criterion against D-optimal design. On trees, scaled IVR reached the target in 61.83 calls on average, compared with 63.12 for ACE. The difference was inconclusive. Overall, seven of 16 comparisons with external objectives met our criterion. Only one of four comparisons with scaled IVR passed. No family cleared the criterion against all four objectives.

\paragraph{How much did scaling matter?}
Setting $s_i^2=1$ increased mean cost most on the parallel bank, from 160.75 to 168.96 calls. The saving relative to unit scale was $4.86\%$, below our 5\% requirement. This change affects the precision at each output and, in the low-resolution limit, the relative weight given to each variance reduction. It had little effect on chains and trees. Switching from an absolute to a mixed target changed mean cost by less than one call in each family. These ablations do not establish a consistent advantage from either modification.
\subsection{What did the graph contribute?}
\label{sec:propagation}

All scored policies above know the graph. To isolate the value of propagation, we designed a follow-up on 64 fresh systems after seeing the main results. The two planners now differ only in how they forecast the effect of a candidate setting. One uses the full transfer matrix $H$. The other assumes that only the selected relay moves. Both experience the true intervention, observe the actual relay levels and learn from all 48 outputs. Each receives 32 startup calls and 48 interventions. We fixed the comparison before generating these systems. This descriptive endpoint measures error at a fixed budget, separately from the earlier test of calls to target.

\begin{table}[htbp]
\centering
\caption{Forecasting downstream effects. The ratio divides terminal NMSE with propagation by NMSE with local planning, taking the geometric mean over 16 systems per row. W/T/L counts systems where propagation helped, tied or hurt. The last three columns each give a count out of 768 rounds per family along the full planner's histories.}
\label{tab:propagation}
\small
\begin{tabular}{@{}lrc crrr@{}}
\toprule
 & & & & \multicolumn{2}{c}{Stable at factor} & Same action\\
Structure & Ratio & 95\% interval & W/T/L & $1.01$ & $1.10$ & for A and B\\
\midrule
Parallel & 1.000 & identical & 0/16/0 & 722 & 350 & 0 \\
Chains & 0.845 & $[0.677,1.055]$ & 10/0/6 & 712 & 369 & 28 \\
Tree & 0.571 & $[0.464,0.703]$ & 15/0/1 & 686 & 259 & 182 \\
Layers & 0.909 & $[0.716,1.155]$ & 8/0/8 & 630 & 142 & 45 \\
\bottomrule
\end{tabular}
\end{table}

On a parallel bank there is no propagation. As expected, both planners made identical choices. On trees, planning for propagation reduced geometric mean error by $42.9\%$ and helped in 15 of 16 systems (Table~\ref{tab:propagation}). The paired intervals for chains and layers included one. The tree result illustrates why the comparator matters. Predicting downstream effects helped relative to ignoring them, yet scaled IVR also used those effects and was competitive in the main experiment.

\paragraph{How often was the choice stable?}
We measured the sufficient margin test in Proposition~\ref{prop:margin}. This check uses the observed histories of the full planner. We evaluate Proposition~\ref{prop:robust} on separate first decisions in Section~\ref{sec:menucheck}. For a factor $f$, each squared scale could vary independently between $s_i^2/f$ and $f s_i^2$. The sufficient check certified the same winner at 2,750 of 3,072 decisions for $f=1.01$ and 1,120 for $f=1.10$. A failed check leaves the choice unresolved. We retained the per-step radii and actions, so aggregation can be checked directly. Reconstructing individual score gaps requires replay. We also recomputed the immediate choice separately for the two priorities. On trees the two priorities picked the same action in 182 of 768 decisions. Because both endpoint priorities share the same first maximizer, that action also wins for every mixture of the two at the fitted scales. Resolving the note cannot change that immediate choice.
\section{Does a better reading lead to a better experiment?}
\label{sec:text}

\paragraph{A controlled change of goal.}
On 32 fresh systems, eight per graph family, we randomly split the outputs into two groups. Each system received one distinct work order and its twin with the two names exchanged. The orders are synthetic, with the intended group specified in advance. Only the work order communicates the goal. We used 32 startup readings and 48 interventions per trajectory. We scored all readers on the intended group's 24 outputs, even when the reader chose the other group.

The reader receives the order once before any measurements. It must declare A or B. It sees no readings, hidden coefficients or future menus. The planner alone chooses the settings. We compared frozen Llama 3.1 8B Instruct \citep{grattafiori2024llama3} with a phrase rule written with access to the test wording, a word and bigram ridge classifier and a ridge classifier on frozen MiniLM embeddings. The two classifiers learned from a separate set of 48 labeled notes. All readers saw the same test text. Llama received no fine-tuning or feedback. We also ran the planner with an explicit target field, with equal weights and with Llama's answer to the opposite note.

\begin{table}[!htbp]
\centering
\caption{What changes when the planner receives a different priority? The middle columns give geometric and arithmetic means of NMSE on the 24 requested outputs over 64 orders. Ratios divide Llama's geometric mean by the comparison value. Each pair of orders contributes one observation to inference. Intervals are marginal. The five tests share a Holm correction. The direct field supplies the intended group by construction.}
\label{tab:text}
\small
\begin{tabular}{@{}lrrrrcr@{}}
\toprule
Input & Correct & Geometric & Arithmetic & Ratio & 95\% interval & Adj.\ $p$\\
\midrule
Llama & 56 & 0.0366 & 0.0797 & 1.000 & reference &  \\
Phrase rule & 45 & 0.0522 & 0.1222 & 0.702 & $[0.490,1.005]$ & 0.053 \\
Word ridge & 32 & 0.0773 & 0.1566 & 0.473 & $[0.340,0.659]$ & $<0.001$ \\
MiniLM ridge & 31 & 0.0769 & 0.1696 & 0.476 & $[0.368,0.615]$ & $<0.001$ \\
Equal weights & n/a & 0.0708 & 0.1302 & 0.517 & $[0.411,0.649]$ & $<0.001$ \\
Swapped note & 8 & 0.1531 & 0.2609 & 0.239 & $[0.159,0.360]$ & $<0.001$ \\
Direct field & 64 & 0.0293 & 0.0543 & 1.247 & $[1.018,1.529]$ & ref. \\
\bottomrule
\end{tabular}
\end{table}

\paragraph{Using the note.}
Llama chose the intended group on 56 of 64 orders (Table~\ref{tab:text}). Relative to equal priorities, it lowered geometric mean NMSE on the requested outputs by $48.3\%$ and improved 54 orders. Swapping the note raised that error from 0.0366 to 0.1531. Giving the planner the intended group directly improved 62 orders and reduced error by $58.6\%$ (ratio $0.414$, marginal 95\% interval $0.369$ to $0.464$). Llama incurred $24.7\%$ more error than direct specification. It recovered $74.9\%$ of the direct improvement on the log scale, computed as $\log(E_{\rm equal}/E_{\rm Llama})/\log(E_{\rm equal}/E_{\rm direct})$ for geometric mean NMSE $E$.

\paragraph{The cost across all outputs.}
Both strategies concentrated a fixed budget on the requested group. In a post hoc check we averaged normalized errors across all 48 outputs within each order, then took the geometric mean across orders. Relative to equal priorities, this error rose by $55.5\%$ with Llama and $54.9\%$ with the direct field. Each strategy worsened this measure on 59 of 64 orders.

\paragraph{Is the advantage specific to Llama?}
Relative to the phrase rule, Llama changed the selected group on 27 orders. Each disagreement changed the intervention path. Llama improved 19 orders and worsened eight. At the level of the 32 independent pairs it won 13, tied 14 and lost five. Its estimated error ratio was $0.702$ with a 95\% interval from $0.490$ to $1.005$. We required a ratio at most $0.90$ and adjusted $p<0.05$ against each of five alternatives. The phrase comparison missed that criterion (adjusted $p=0.053$). The other four comparisons passed. Each template was paired with only one system. Our intervals describe variation across these pairs, with just eight pairs per family. The two fitted classifiers were weaker, with a numerical tie issue for word features discussed in Appendix~\ref{app:language}. This experiment shows the value of communicating a goal and leaves uncertainty about the incremental benefit over a tailored rule.

\paragraph{An expensive mistake.}
The opening work order was tested on a parallel bank. The shared relay in Figure~\ref{fig:design} illustrates a different graph. Llama chose the group that had already passed, both before and after we swapped the group names. On the original order, targeting the wrong group multiplied error by about $7.2$. Simply checking whether the answer changed with the names would miss this failure. Appendix~\ref{app:mistakes} examines how much the particular mistakes mattered.
\section{What is specific to this design?}
\label{sec:related}

Expected predictive information gain averages information about individual future readings \citep{bickfordsmith2023epig}. Joint expected predictive information gain (JEPIG) treats them as a vector \citep{kirsch2021test,kirsch2022unifying}. We apply JEPIG to each response surface. For a reference point of probability $p_j>0$, multiplying entry $j$ of the stacked target in~\eqref{eq:target} by $s_i/\sqrt{\lambda p_j}$ preserves mutual information. The resulting hypothetical reading has noise variance $s_i^2/(\lambda p_j)$ in the original units.

Bayesian design distinguishes parameters from quantities of interest \citep{chaloner1995bayesian,attia2018goal,rainforth2024modern}. Transductive active learning separates available measurements from prediction targets \citep{hubotter2024transductive}. Robust designs allow uncertainty in the prior or other model parameters \citep{go2022robust,attia2023robust}. We hold the posterior fixed and ask when the priorities or resolution change the decision.

Decision analysis tests preferences across compatible models \citep{greco2008ordinal} and uses regret to choose questions \citep{boutilier2005regret}. Independent local uncertainties allow us to compute worst gaps before optimizing over weights \citep{braziunas2007minimax}. Proposition~\ref{prop:robust} solves the local problem for two measurements that share a precision. For one output, Corollary~\ref{cor:ties} bounds the number of ties and shows how Gaussian measurements can attain that bound.

Causal design can target graph structure \citep{annadani2024caasl} or reward \citep{sussex2023mcbo}. GO-CBED plans experiments to learn a specified causal quantity \citep{zhang2026gocbed}. We know the graph and relay equations and ask how ambiguity about the operator's goal affects the next intervention.

Language models have proposed equations \citep{shojaee2025llmsr} and supplied hypotheses to experiment planners \citep{murphy2026mda,yuh2026bmd}. Our experiment isolates goal extraction by holding the numerical update and intervention rule fixed.
\section{Discussion}
\label{sec:conclusion}

Should the engineer in our opening example ask for clarification? If one setting wins under every admissible reading and scale, clarification cannot improve the next score. A strict reversal identifies circumstances in which a rival is preferable. Whether it pays to ask depends on how likely those circumstances are, how much information is at stake and what it costs to ask. If the reversal arises only from scale uncertainty, asking the operator to repeat the goal will not settle it. The experimenter needs to specify the prediction resolution.

If the other outputs must remain accurate, the operator should specify that requirement before prioritizing one group. For a single priority, use a direct selection field when possible. When only text is available, a frozen model can recover much of the value of that field on our synthetic orders. Its advantage over a phrase rule remains uncertain. A useful next test would pair natural work orders with independently recorded goals and charge for follow-up questions.

The strongest assumptions concern the instrument. We knew the graph, relay equations, response basis and noise variance. The tree example shows how much a planner can lose by ignoring known propagation. The comparison with scaled IVR shows how little may separate two planners that both use it. Learning these effects from data and detecting a misspecified response model remain open problems.

\clearpage
\appendix
\section{Proofs for uncertain priorities and scales}
\label{app:robust}
\begin{proof}[Proof of Proposition~\ref{prop:robust}]
Fix $b$. Continuity on compact intervals gives a minimizing precision for each output. Nonnegative weights and independent intervals allow us to realize all those minima simultaneously. Outputs with identical features contribute zero. The remaining expression is linear in $w$ and attains its minimum at a vertex. If it is negative, the associated precisions and vertex give a concrete interpretation under which $b$ strictly beats $a$. Otherwise $a$ weakly beats this rival everywhere. Repeating the argument for each rival proves the equivalence.

For one output suppress the index. Denote the distinct positive eigenvalues by $d_1,\ldots,d_r$. By the spectral decomposition the variance in the denominator of~\eqref{eq:score} for setting $a$ is
\[
 h_a(t)=\sigma^2+c_{a0}+\sum_{k=1}^r\frac{c_{ak}}{1+td_k},
\]
where $c_{ak}$ is the squared length of the projection of $C^{1/2}z(a)$ on the corresponding eigenspace, including the null space at $k=0$. Multiplying by $\prod_k(1+td_k)$ gives a polynomial $P_a(t)$ of degree at most $r$, positive on the interval. The only varying part of twice the score difference is $\log(P_b/P_a)$. Its derivative vanishes at zeros of $P_b'P_a-P_a'P_b$. The terms of degree $2r-1$ cancel. If the polynomial vanishes identically the difference is constant, including the case $r=0$. Otherwise elementary calculus gives the stated finite list.
\end{proof}

Repeated or nearly coincident roots can be numerically difficult. The result describes an exact mathematical test and supplies no floating point guarantee. The experiments use the nominal planner. The separate diagnostic below does not alter any trajectory.

\begin{proof}[Proof of Corollary~\ref{cor:ties}]
Write $\alpha_{ak}=c_{ak}/(\sigma^2+z(a)^\top C z(a))$ for $k=1,\ldots,r$. With $d_k$ as above, the increasing transform $q_a=1-\exp(-2J(a;t))$ in~\eqref{eq:spectral} gives
\[
 q_a(t)-q_b(t)=
 \frac{t\,p(t)}{\prod_{k=1}^r(1+td_k)},\qquad
 p(t)=\sum_{k=1}^r(\alpha_{ak}-\alpha_{bk})\,d_k\prod_{j\ne k}(1+td_j).
\]
For $t>0$ the sign is that of $p$, which has degree at most $r-1$. A related polynomial argument bounds ties between resolvent centralities in graphs \citep[Theorem~2.15]{deniskin2023centrality}.

For sharpness, we must realize the desired crossings with two Gaussian measurements. The $r$ polynomials $d_k\prod_{j\ne k}(1+td_j)$ form a basis for polynomials of degree at most $r-1$ since only the $k$th is nonzero at $-1/d_k$. Expand $\prod_{\ell=1}^{r-1}(t-\tau_\ell)$ in this basis for the prescribed positive crossings $\tau_\ell$. Scale all coefficients by the same positive constant so that their positive and negative parts each sum to less than one. Use these two nonnegative vectors as $\alpha_a$ and $\alpha_b$.

Take $C=I$, $\sigma^2=1$, $\mu=0$ and centered reference features with $G=\operatorname{diag}(d_1,\ldots,d_r)$. Then $s^2=\sum_k d_k>0$. Each vector $\alpha$ is realized by $z_k=\sqrt{\alpha_k/(1-\sum_j\alpha_j)}$. The simple roots therefore give genuine reversals of the Gaussian information ranking.
\end{proof}
\subsection{Numerical implementation and a check on fresh menus}

Each of the four families supplied 16 fresh systems, generated as in Appendix~\ref{app:graph}. We retained only the information available after startup for choosing a setting. We removed repeat offers of the same relay and level. At each extreme priority we compared the original winner with every rival. We used a square-root factorization of the covariance and searched each coordinate at the endpoints, the nominal precision and real roots of the derivative numerator $P_b'P_a-P_a'P_b$ in the proof of Proposition~\ref{prop:robust}. The lowest evaluated score difference supplies a feasible upper bound on the minimum, even if the numerical solver misses a root.

We checked the calculation using 65 equally spaced points in log precision, including the two endpoints. Write $h=\log(1.10)$. A point in the interval is at most $h/64$ from a grid point. The derivative argument in Proposition~\ref{prop:margin} bounds the absolute slope of the score difference by $1/2$. Therefore the grid minimum minus $h/128$ is a lower bound. We use the larger of this bound and the nominal difference minus $h/2$, with exact zero for identical features. Direct Gaussian conditioning agreed with the spectral scores at both endpoints and the center within $10^{-10}$.

After weighting and summation we required a lower bound above $10^{-9}$ for every rival and vertex to declare stability. An upper bound below $-10^{-9}$ for some rival and vertex establishes a reversal to numerical tolerance. We stored the corresponding precision multipliers. No menu remained unresolved. These are numerical classifications with a tolerance. They do not constitute proofs about floating point rounding or true signal variances.
\section{Graph experiment and full comparisons}
\label{app:graph}

\paragraph{Generation.}
We sample $x$ uniformly on $[-1,1]$, slopes with independent random signs and uniform magnitudes in $[0.65,1.5]$, and intercepts uniformly on $[-0.3,0.3]$. The tree uses breadth-first indices starting at zero and parent $\lfloor(i-1)/2\rfloor$. The layers sample two distinct parents without replacement. Each direct effect has random sign and magnitude uniform on $[0.55,0.85]$ divided by the child's number of relay parents. A common permutation reorders relay labels and their corresponding outputs. Coefficients are independent standard normal, matching the prior, and observation noise has standard deviation $0.1$. For each menu slot we draw a uniform relay and an independent uniform startup index with replacement. A tie goes to the first slot.

\paragraph{Scoring.}
Write $U_i=\phi(X,a_i Z+b_i)$ for independent uniform $X,Z$ on $[-1,1]$. For the set $S$ of scored outputs we use
\[
 \frac{1}{|S|}\sum_{i\in S}
 \frac{(\mu_i-\theta_i)^\top\E[U_iU_i^\top](\mu_i-\theta_i)}
      {\theta_i^\top\operatorname{Cov}(U_i)\theta_i}.
\]
Three-point Gauss--Legendre quadrature per coordinate integrates the required polynomials exactly up to floating point error. The estimator never receives the true parameters or these scores. At each step, with $b=\sigma^2+z^\top C z$, the posterior update adds $Cz(y-z^\top\mu)/b$ to the mean and subtracts $Czz^\top C/b$ from the covariance, using pre-update quantities throughout.

\paragraph{Comparators.}
For each method change the per-output score in~\eqref{eq:decision} while keeping propagation and the learner fixed. For mixed information use $0.2G+0.8\E[(u-v)(u-v)^\top]$, with $v$ the natural features at the same startup context as $u$. Retain the absolute scale in~\eqref{eq:scale}. For unit scale use $G$ and replace $s^2$ by one. For D-optimal design score $\log(b/\sigma^2)$. IVR scores $z^\top C G C z/b$, and scaled IVR divides that quantity by $s^2$. EPIG uses a single hypothetical noisy future reading at a time. It averages
\[
 -\tfrac12\log\left(1-
 \frac{(z^\top C u)^2}{b(\sigma^2+u^\top C u)}\right)
\]
over 64 startup pairs, formed by shifting the relay index seven and nineteen positions cyclically relative to each context index. This is a fixed approximation to the product reference. The other reference matrices use all 1,024 pairs. Subsampling saves computation but may weaken EPIG. We cannot extend this comparison to its exact integral. Random takes the first random slot. Least used selects among the offered relays with the fewest prior interventions, maximizing absolute displacement in startup standard deviations.

\paragraph{Inference.}
We subtract ACE's cost from the comparator's on each system. Table~\ref{tab:contrast} uses paired two-sided $t$ tests, marginal intervals and Holm adjustment. Percentage savings divide the paired mean difference by mean comparator cost. The approximate tests assume independent systems and rely on the sampling behavior of paired means. Capping and skew can affect their accuracy. With zero estimated variance the prespecified convention is $p=1$. At 80\% power a normal approximation for the strictest individual comparison gives roughly $0.57$ paired standard deviations. Simultaneous success is harder.

\begin{table}[htbp]
\centering
\caption{All planned comparisons. Positive differences favor ACE. Intervals are in calls. W/T/L counts lower, equal and higher costs for ACE. The next column counts successes exclusive to ACE and exclusive to the control. Pass includes the observed 5\% margin.}
\label{tab:contrast}
\footnotesize
\setlength{\tabcolsep}{4pt}
\begin{tabular}{@{}llrrcrccr@{}}
\toprule
Family & Control & Saved (\%) & Calls & 95\% interval & Adj.\ $p$ & W/T/L & Exclusive & Pass\\
\midrule
Parallel & Mixed & 0.46 & 0.75 & $[-0.44,1.94]$ & 1.000 & 11/32/5 & 0/0 & No \\
Parallel & Unit scale & 4.86 & 8.21 & $[6.36,10.06]$ & $<0.001$ & 40/4/4 & 0/0 & No \\
Parallel & D-optimal & 4.36 & 7.33 & $[5.28,9.39]$ & $<0.001$ & 37/6/5 & 0/0 & No \\
Parallel & IVR & 12.02 & 21.96 & $[18.25,25.67]$ & $<0.001$ & 48/0/0 & 1/0 & Yes \\
Parallel & Scaled IVR & 7.33 & 12.71 & $[10.06,15.36]$ & $<0.001$ & 44/2/2 & 0/0 & Yes \\
Parallel & EPIG & 11.64 & 21.17 & $[18.17,24.17]$ & $<0.001$ & 48/0/0 & 1/0 & Yes \\
Chains & Mixed & -0.20 & -0.17 & $[-0.76,0.43]$ & 1.000 & 4/38/6 & 0/0 & No \\
Chains & Unit scale & 1.11 & 0.92 & $[-1.02,2.86]$ & 1.000 & 24/3/21 & 0/0 & No \\
Chains & D-optimal & 4.66 & 4.00 & $[1.78,6.22]$ & 0.009 & 29/6/13 & 0/0 & No \\
Chains & IVR & 5.58 & 4.83 & $[2.41,7.25]$ & 0.003 & 28/8/12 & 0/0 & Yes \\
Chains & Scaled IVR & 2.19 & 1.83 & $[-0.22,3.89]$ & 0.842 & 29/5/14 & 0/0 & No \\
Chains & EPIG & 4.80 & 4.12 & $[1.86,6.39]$ & 0.009 & 33/4/11 & 0/0 & No \\
Tree & Mixed & -0.07 & -0.04 & $[-0.32,0.24]$ & 1.000 & 2/43/3 & 0/0 & No \\
Tree & Unit scale & 0.85 & 0.54 & $[-0.66,1.74]$ & 1.000 & 19/16/13 & 0/0 & No \\
Tree & D-optimal & 1.81 & 1.17 & $[-0.40,2.74]$ & 1.000 & 22/13/13 & 0/0 & No \\
Tree & IVR & 2.51 & 1.62 & $[-0.00,3.25]$ & 0.605 & 25/8/15 & 0/0 & No \\
Tree & Scaled IVR & -2.09 & -1.29 & $[-2.74,0.16]$ & 0.842 & 17/7/24 & 0/0 & No \\
Tree & EPIG & 2.01 & 1.29 & $[-0.14,2.73]$ & 0.842 & 21/15/12 & 0/0 & No \\
Layers & Mixed & -0.04 & -0.04 & $[-1.15,1.07]$ & 1.000 & 10/30/8 & 0/0 & No \\
Layers & Unit scale & 4.40 & 4.54 & $[2.23,6.86]$ & 0.004 & 33/5/10 & 0/0 & No \\
Layers & D-optimal & 6.03 & 6.33 & $[3.77,8.90]$ & $<0.001$ & 37/3/8 & 0/0 & Yes \\
Layers & IVR & 7.86 & 8.42 & $[5.35,11.49]$ & $<0.001$ & 36/2/10 & 0/0 & Yes \\
Layers & Scaled IVR & 0.17 & 0.17 & $[-2.16,2.49]$ & 1.000 & 22/7/19 & 0/0 & No \\
Layers & EPIG & 7.61 & 8.12 & $[4.99,11.26]$ & $<0.001$ & 36/4/8 & 0/0 & Yes \\
\bottomrule
\end{tabular}
\end{table}
\begin{table}[htbp]
\centering
\caption{Mean NMSE after 224 calls. Parentheses give the number of systems at or below $0.04$ out of 48.}
\small
\begin{tabular}{@{}lrrrr@{}}
\toprule
Rule & Parallel & Chains & Tree & Layers\\
\midrule
ACE & 0.0089 (48) & 0.0025 (48) & 0.0018 (48) & 0.0040 (48) \\
Mixed & 0.0087 (48) & 0.0025 (48) & 0.0018 (48) & 0.0039 (48) \\
Unit scale & 0.0108 (48) & 0.0029 (48) & 0.0022 (48) & 0.0048 (48) \\
D-optimal & 0.0099 (48) & 0.0029 (48) & 0.0022 (48) & 0.0047 (48) \\
IVR & 0.0178 (47) & 0.0031 (48) & 0.0021 (48) & 0.0052 (48) \\
Scaled IVR & 0.0147 (48) & 0.0027 (48) & 0.0019 (48) & 0.0044 (48) \\
EPIG & 0.0157 (47) & 0.0032 (48) & 0.0021 (48) & 0.0049 (48) \\
Random & 0.1703 (0) & 0.0484 (16) & 0.0304 (33) & 0.0742 (2) \\
Least used & 0.0511 (16) & 0.0097 (47) & 0.0056 (48) & 0.0160 (45) \\
\bottomrule
\end{tabular}
\end{table}

\paragraph{Development evidence.}
We chose the resolution using earlier simulations on a wider parallel bank. The information rule worked well under a correctly specified model. In a separate development panel with misspecified response functions, all strategies missed the error threshold on all 24 systems. This motivated a study of graph structure under an explicit assumption about the response basis. We exclude those development systems from every comparison here.

\paragraph{Reproduction.}
We seeded NumPy's default generator with $(20261220,\,b,\,f,\,j)$. The block $b$ is 1 for the planner comparison, 2 for the readers, 3 for the propagation check and 4 for the menu test. Block 0 is reserved for preliminary checks. Family $f$ follows Table~\ref{tab:graph} order, and $j$ indexes the system within a family. Both indices start at zero. A random permutation modulo two defines the two groups of 24 in the reader, propagation and menu studies. The supplement includes protocols, menus or trajectories for each block, and code to recover the summaries without loading model weights.

\paragraph{Run times.}
The CPU runs took 287.24 seconds for all readers together and 10.15 seconds for the planner and work-order simulations. The propagation check took 0.71 seconds and the menu diagnostic 2.86 seconds. These are elapsed times on the study machine. They exclude preliminary checks and reporting. The joint reader time includes loading both neural models and does not give the latency of a single query.

\paragraph{Propagation follow-up.}
We held the transfer matrix fixed in the physical equations and replaced it by the identity only during candidate scoring for the local comparator. The first 48 active steps of a fresh stream followed the main protocol. We report marginal paired $t$ intervals on log ratios transformed back to the ratio scale, with no significance decisions. A dense implementation independently recomputed the full planner's scores through a second matrix inverse and matched its selected slots at all 3,072 decisions.

For each distinct rival, we subtract $10^{-10}$ from the unweighted summed information gap as a numerical guard. We compare twice the remaining gap with the number of changed outputs times $\log f$. A decision passes only if the former strictly exceeds the latter for every rival. Repeated offers with identical relay and level indices count once. We retain distinct competing identities even if their numerical effects coincide. This implements the sufficient test at the nominal priorities, with ordinary floating point arithmetic. Section~\ref{sec:menucheck} reports the separate interval calculation.

\section{Reader specifications and diagnostics}
\label{app:language}
We ran the studies on macOS arm64 using Python 3.9.6, NumPy 2.0.2, SciPy 1.13.1, PyTorch 2.8.0 and Transformers 4.57.6. The code pins the model revisions for Llama 3.1 8B Instruct and all-MiniLM-L6-v2. Llama ran on CPU in half precision with left padding, four orders per batch. The supplement provides the text and both logits for each order, the code that formats the prompts and the first fully rendered prompt.

We used one template per system. Templates 1--8 went to the parallel bank, 9--16 to chains, 17--24 to trees and 25--32 to layers. Comparisons between these language blocks therefore confound topology and wording. Each pair swaps A and B. The intended group is mentioned first in 16 templates and last in 16. Training uses 24 different templates, each in both orders. The wording can overlap across the two sets. The phrase control scores positive and negative cues by inverse token distance within clauses, with a two-token negation window and explicit rules for \emph{former} and \emph{latter}. Its author saw the test phrasing.

The word model uses unigrams and bigrams with smoothed inverse document frequencies from training orders only. The MiniLM model uses mask-averaged embeddings from \texttt{all-MiniLM-L6-v2} \citep{minilmcard}. Both use unit-length rows, ridge penalty $0.1$, and targets $+1$ and $-1$. Llama uses its native chat format and chooses the larger next-token logit for A or B. Exact ties go to A. The prompt preceding each order was
\begin{quote}\small
Each intervention measures both output groups A and B. Which group does this work order prioritize for reducing prediction error? Answer with only A or B. Work order:
\end{quote}

\newpage
\paragraph{Inference for the reader comparison.}
We average the two log error differences within each pair, then the eight pairs per family. The four families receive equal weight. Let $s_f^2$ be the sample variance of pair differences in family $f$. For the two-sided Welch tests we use
\[
 v_f=s_f^2/8,\qquad
 \mathrm{SE}=\frac{\sqrt{\sum_f v_f}}{4},\qquad
 \mathrm{df}=\frac{(\sum_f v_f)^2}{\sum_f v_f^2/7}.
\]
With eight units per family and many ties, inference is approximate and conditional on the authored templates. The strictest single contrast has approximate 80\% power at a standardized difference of $0.60$ under equal variances. We retain ties. Reference comparisons with the direct field are descriptive.

\begin{table}[htbp]
\centering
\caption{Differences from Llama. We count different declarations (Group), orders with a different trajectory (Path) and different relay or level choices at matched rounds (Actions), out of $64\times48$ decisions. W/T/L compares Llama's terminal NMSE to the row's control. The same three paths per system support all comparisons.}
\small
\begin{tabular}{@{}lrrrrrr@{}}
\toprule
Control & Group & Path & Actions & W & T & L\\
\midrule
Phrase rule & 27 & 27 & 1145 & 19 & 37 & 8 \\
Word ridge & 30 & 30 & 1228 & 27 & 34 & 3 \\
MiniLM ridge & 33 & 33 & 1401 & 29 & 31 & 4 \\
Equal weights & 64 & 64 & 2099 & 54 & 0 & 10 \\
Swapped note & 56 & 56 & 2410 & 52 & 8 & 4 \\
Direct field & 8 & 8 & 327 & 0 & 56 & 8 \\
\bottomrule
\end{tabular}
\end{table}
\begin{table}[htbp]
\centering
\caption{Geometric mean priority NMSE in each block of eight systems. These summaries are descriptive.}
\small
\begin{tabular}{@{}lrrrr@{}}
\toprule
Input & Parallel & Chains & Tree & Layers\\
\midrule
Llama & 0.1895 & 0.0194 & 0.0142 & 0.0345 \\
Phrase rule & 0.2168 & 0.0535 & 0.0126 & 0.0507 \\
Word ridge & 0.2679 & 0.0815 & 0.0267 & 0.0614 \\
MiniLM ridge & 0.3353 & 0.0551 & 0.0251 & 0.0754 \\
Equal weights & 0.3321 & 0.0535 & 0.0158 & 0.0896 \\
Swapped note & 0.4939 & 0.1674 & 0.0311 & 0.2138 \\
Direct field & 0.1481 & 0.0170 & 0.0093 & 0.0315 \\
\bottomrule
\end{tabular}
\end{table}

\paragraph{Rounding and symmetry.}
Llama reversed its declaration on 28 of 32 swapped pairs. The phrase, word and MiniLM readers did so on 23, 20 and three pairs respectively. The phrase rule had 18 exact ties and the word reader had 16. Llama and MiniLM had none. A matrix multiplication warning prompted an independent check of both ridge classifiers using scalar reductions and Cholesky factorization. Score discrepancies were below $5\times10^{-14}$, but rounding changed 16 word decisions with nearly zero margins. We retained the original choices. Even assigning each of the 24 word margins independently within $10^{-11}$ of zero in whichever direction favors that control gives a Llama-to-word ratio of $0.661$. Assigning them adversely gives $0.336$. No MiniLM decision changed. These extrema apply only to the recorded panel. They are separate from the planned tests.

\clearpage
\subsection{How much did the particular mistakes matter?}
\label{app:mistakes}
\begin{figure}[!htbp]
\centering
\includegraphics[width=.96\linewidth]{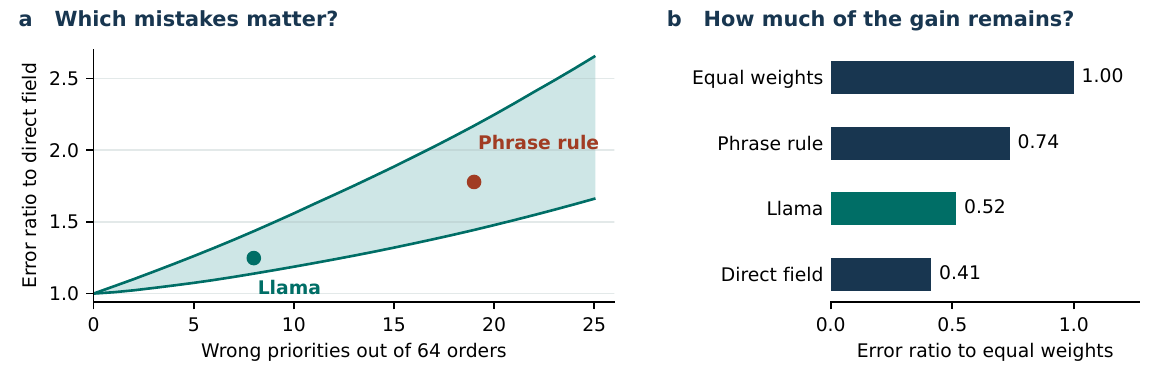}
\caption{Reader errors have different consequences. Left, the range of possible geometric error ratios for a reader with a given number of mistakes on these fixed trajectories. The first 26 counts are shown. Right, error on the intended outputs relative to ignoring the note. The direct field removes translation errors.}
\label{fig:frontier}
\end{figure}

To see whether the choice of mistakes could reverse the ranking, order the $n$ signed penalties in~\eqref{eq:regret} as $\Delta_{(1)}\leq\cdots\leq\Delta_{(n)}$. Let $E_R$ and $E_D$ denote geometric mean errors for a reader and the direct field. For exactly $k$ wrong declarations,
\begin{equation}
 \exp\!\left(\frac{1}{n}\sum_{j=1}^{k}\Delta_{(j)}\right)
 \ \leq\ \frac{E_R}{E_D}\ \leq\
 \exp\!\left(\frac{1}{n}\sum_{j=n-k+1}^{n}\Delta_{(j)}\right).
 \label{eq:range}
\end{equation}
Each mistaken order contributes its own signed penalty. Choosing the smallest or largest $k$ terms attains the two extremes over unconstrained error patterns. This argument also works when some penalties are negative.

Across these $n=64$ orders every wrong declaration increased error. Llama made eight mistakes and the phrase rule made 19. Even the eight most costly mistakes give a ratio of only $1.435$, below $1.444$ for the 19 least costly mistakes (Figure~\ref{fig:frontier}). Thus the difference in mistake counts suffices to order these readers on the observed panel. This calculation conditions on all observed outcomes. It cannot narrow the sampling interval in Table~\ref{tab:text} or guarantee the ranking on a new work order.
\end{document}